\documentclass[letterpaper]{article} 
\usepackage[preprint]{aaai2027}

\usepackage[hyphens]{url}  
\usepackage{graphicx} 
\usepackage{natbib}  
\usepackage{caption} 
\usepackage{amsmath} 
\usepackage{amsfonts}
\usepackage{multirow} 
\usepackage[table]{xcolor} 

\usepackage{float} 
\usepackage{algorithm}
\usepackage{algorithmic}

\usepackage{newfloat}
\usepackage{listings}
\DeclareCaptionStyle{ruled}{labelfont=normalfont,labelsep=colon,strut=off} 
\floatstyle{ruled}
\newfloat{listing}{tb}{lst}{}
\floatname{listing}{Listing}

\usepackage{booktabs}

\usepackage{xspace}
\newcommand{\ourmethod}{AM-TEC\xspace}
\title{AM-TEC: Action-Relevant Multimodal Token Routing via Expert Choice in Vision-Language-Action Models}

\author{
    Shichao Fan\textsuperscript{\rm 1,2,3}, 
    Kun Wu\textsuperscript{\rm{3}}, Zhuo Zhou\textsuperscript{\rm{2}}, Wenxi Huang\textsuperscript{\rm{2}}, Ensong Liu\textsuperscript{\rm{3,4}},Xinhua Wang\textsuperscript{\rm{3}}, \\ Chengshi Shi\textsuperscript{\rm{3}},
    Hongxi Yan\textsuperscript{\rm{2}}, Yifei Li\textsuperscript{\rm{1}}, Xiang Cheng\textsuperscript{\rm{4}}, Zhengping Che\textsuperscript{\rm{3}}\corresponding, Qingjie Liu\textsuperscript{\rm{2}}\corresponding, Min Wan\textsuperscript{\rm{1}}
}
\affiliations{
    \textsuperscript{\rm 1}School of Mechanical Engineering and Automation, Beihang University \\
    \textsuperscript{\rm 2}State Key Laboratory of Virtual Reality Technology and Systems, SCSE, Beihang University \\
    \textsuperscript{\rm 3}Beijing Innovation Center of Humanoid Robotics 
    \textsuperscript{\rm 4}Peking University \\
    \{ShichaoFan, qingjie.liu\}@buaa.edu.cn, z.che@x-humanoid.com

}

\begin{document}

\maketitle


\begin{abstract}
Vision-language-action (VLA) models provide general-purpose capabilities for robotic manipulation. 
However, adapting them to downstream sensory configurations does not always benefit from richer inputs: single-view observations can outperform multi-view fusion, while introducing modalities scarce or absent during pretraining, such as tactile sensing, can reduce performance. 
These results suggest that uniformly processing all sensory tokens may be suboptimal because their relevance to action generation varies across task stages.
To address this issue, we propose \ourmethod (\textbf{A}ction-Relevant \textbf{M}ultimodal \textbf{T}oken Routing via \textbf{E}xpert \textbf{C}hoice), a mixture-of-experts framework in which an always-on Shared Expert processes the complete multimodal sequence and an \emph{Expert-Choice Token Router} selects a subset of tokens for additional expert processing.
We further introduce \emph{Temporal Motion-Saliency Guidance}, which uses temporal motion information to guide ECTR toward motion-salient tokens.
Experiments on long-horizon and visuo-tactile simulation benchmarks, as well as real-world tasks with a humanoid robot, show that \ourmethod improves manipulation performance over baseline methods and makes more effective use of tactile sensing in contact-rich manipulation.
\end{abstract}



\section{Introduction}

Vision-language-action (VLA) models have demonstrated strong general-purpose capabilities in robotic manipulation. Built on pretrained vision-language models (VLMs)~\cite{bai2023qwen,gao2023llama,li2023blip,liu2023visual,beyer2024paligemma,wang2024qwen2}, they combine semantic and visual priors with large-scale robot data to learn action generation from sensory observations. Representative models, including RT-2~\cite{zitkovich2023rt}, OpenVLA~\cite{kim2024openvla}, the $\pi$ series~\cite{black2024pi_0,intelligence2025pi_05}, GR00T~\cite{bjorck2025gr00t}, and XR-1~\cite{fan2025xr}, process language instructions and visual observations as tokenized representations and provide general-purpose backbones for downstream post-training. However, adapting a pretrained VLA to a new embodiment may introduce a different sensory configuration, including a distinct multi-view camera setup and tactile signals that are scarce or absent during pretraining.

\begin{figure*}
\begin{center}
\includegraphics[width=\textwidth, trim=0 180 0 0,clip]{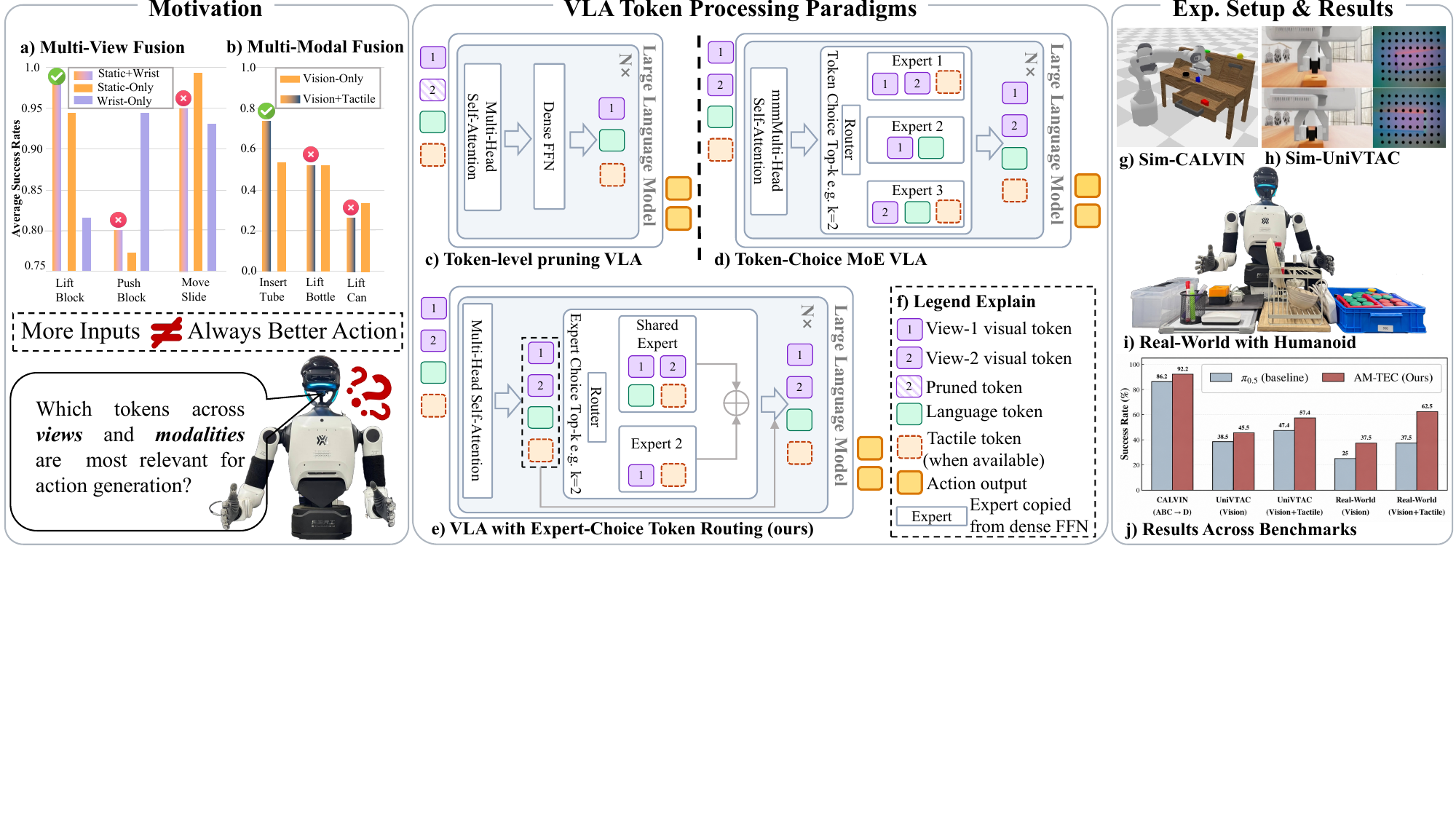}
\end{center}
\caption{\textbf{Motivation and overview of \ourmethod.}
    \textbf{(a--b)} Adding multiple views or tactile inputs degrades performance on some tasks, motivating action-relevant token selection.
    \textbf{(c--f)} Unlike token pruning, which removes tokens, and token-choice MoEs, which process all tokens without sequence-level competition, \ourmethod retains the complete sequence while expert selects tokens for additional processing. In (e), View-1 and tactile tokens are
    selected by extra expert, whereas the remaining tokens receive none.
    \textbf{(g--j)} Evaluations on CALVIN, UniVTAC, and real-world humanoid manipulation show improvements.}
\label{fig:teaser}
\end{figure*}

Multi-view observations and tactile sensing can provide complementary spatial and contact information for precise manipulation.
However, these inputs lengthen the token sequence, and the relevance of tokens varies across task stages. A wrist camera can provide close-up interaction cues when the manipulated object is occluded in the static-camera view, but the two views may contain overlapping information when both capture the same interaction. Similarly, tactile signals are most informative during contact-rich stages. As shown in Fig.~\ref{fig:teaser}(a,b), under matched post-training settings, fusing the wrist-camera and static-camera views reduces success on \textit{Push Block} from 94.0\% with the wrist view alone to 80.0\%, while adding tactile input reduces success on \textit{Lift Can} from 34.0\% to 23.0\%. These results show that more sensory input is not inherently beneficial. We therefore ask: \textit{how can a VLA dynamically allocate additional processing to action-relevant tokens across multi-view visual and visuo-tactile inputs without discarding potentially useful context?}

Existing methods address token relevance through token pruning (Fig.~\ref{fig:teaser}(c)) or sparse expert routing (Fig.~\ref{fig:teaser}(d)). Importance-aware pruning ranks visual tokens and removes those considered less relevant~\cite{liu2025vla,pei2025action,li2026bfa++}, reducing computation but making the removed context unavailable if it becomes useful later. Sparse mixture-of-experts (MoE) methods instead assign experts according to task instructions, action representations, or embodiment structure~\cite{li2026ditea,shen2025expertise,du2025himoe}. However, they determine expert assignment rather than which tokens should receive additional computation. Our central thesis is simple: token relevance should determine where computation is added, not which tokens are removed. As previewed in Fig.~\ref{fig:teaser}(e), this principle combines an always-on pathway for the complete multimodal sequence with capacity-limited routing that directs additional expert processing to a subset of multimodal tokens.

To realize this principle, we propose \textbf{\ourmethod} (\textbf{A}ction-Relevant \textbf{M}ultimodal \textbf{T}oken Routing via \textbf{E}xpert \textbf{C}hoice), a sparse MoE framework that selectively allocates additional expert capacity across multimodal tokens. In the post-training setting studied here, we instantiate \ourmethod through sparse upcycling, converting each pretrained FFN into an always-on Shared Expert and a capacity-limited Routed Expert, both initialized from the pretrained weights. The Shared Expert processes the complete multimodal sequence, while ECTR selects a subset of visual and tactile tokens for additional Routed Expert processing under a fixed capacity budget without removing the remaining tokens.
\ourmethod converts each pretrained feed-forward network (FFN) into an always-on Shared Expert and a capacity-limited Routed Expert, both initialized from the same pretrained weights. The Shared Expert processes the complete visual-language sequence, while the \emph{Expert-Choice Token Router (ECTR)} selects a subset of tokens for the Routed Expert, creating competition for a fixed routing budget without removing the remaining tokens. 
The Shared Expert processes the complete multimodal sequence, while ECTR allows visual and tactile tokens to compete for additional Routed Expert processing under a fixed capacity budget.
We further introduce \emph{Temporal Motion-Saliency Guidance (TMSG)}, which uses the error in predicting each token's future feature as a self-supervised proxy for temporal change and provides a soft routing signal that guides ECTR toward dynamically informative tokens.

We evaluate \ourmethod on the CALVIN long-horizon benchmark~\cite{mees2022calvin}, the UniVTAC visuo-tactile benchmark~\cite{chen2026univtac}, and four real-world manipulation tasks on a tactile-enabled humanoid robot. On CALVIN, \ourmethod increases the average sequence length (Avg.\ Len.) from 4.31 to 4.61 and outperforms token-choice routing variants under the same experimental setup. On UniVTAC, \ourmethod improves average success over matched baselines from 38.5\% to 45.5\% with vision only and from 47.4\% to 57.4\% with tactile input. In the real-world experiments, \ourmethod with tactile sensing achieves an average success rate of 62.5\%, compared with 37.5\% for the direct tactile-fusion baseline. These results indicate that selective token routing improves aggregate performance in both vision-only and tactile-augmented VLA post-training.
In summary, our main contributions are:
\begin{itemize}
    \item We introduce \ourmethod, a sparse MoE framework that allocates limited additional expert capacity through competition among multimodal tokens. Its ECTR selects tokens for additional processing, while an always-on Shared Expert processes the complete multimodal sequence initialized from the pretrained FFN.
    
    \item We propose TMSG, a self-supervised guidance mechanism that uses token-wise future-feature prediction error as a proxy for temporal change to guide ECTR without token-importance annotations.
    
    \item We evaluate \ourmethod on two simulation benchmarks and four real-world humanoid tasks spanning long-horizon and contact-rich manipulation, demonstrating its effectiveness in vision-only and tactile-augmented settings.
\end{itemize}

\section{Related Work}

\paragraph{Vision-Language-Action Models.}
Recent VLA models learn transferable representations from heterogeneous robot datasets~\cite{walke2023bridgedata,o2024open,wu2024robomind,hou2025robomind}. Beyond the general-purpose backbones discussed above, representative models include RDT-1B~\cite{liu2024rdt}, CrossFormer~\cite{doshi2024scaling}, GR-3~\cite{cheang2025gr}, HybridVLA~\cite{liu2025hybridvla}, UniVLA~\cite{bu2025univla}, and MLA~\cite{liu2026mla}. Despite differences in architecture, action representation, and training, these policies are commonly adapted using demonstrations from target tasks and embodiments. We study this post-training setting when the target embodiment introduces a distinct multi-view camera setup or tactile sensing scarce or absent during pretraining.

\paragraph{Conditional Computation and Token Importance.}
\noindent\textbf{(\textit{i}) Sparse Expert Routing.}
VLA MoEs specialize experts across tasks, actions, or embodiments: DiTEA~\cite{li2026ditea} uses instruction-based selection, AdaMoE~\cite{shen2025expertise} decouples expert selection from weighting, and HiMoE-VLA~\cite{du2025himoe} employs hierarchical experts. These methods address expert assignment rather than which tokens receive additional computation. Expert Choice~\cite{zhou2022mixture} lets each expert select a fixed token budget, while Mixture-of-Depths~\cite{raposo2024mixture} selects tokens that execute each Transformer block. Unlike Mixture-of-Depths, our method retains an always-on FFN initialized from pretrained weights for all multimodal tokens and uses Expert-Choice routing to allocate additional FFN processing by learned relevance.
\noindent\textbf{(\textit{ii}) Token Importance Estimation.}
VLA-Pruner~\cite{liu2025vla} combines semantic and action-related attention, ADP~\cite{pei2025action} uses end-effector dynamics to vary token retention across manipulation stages, and BFA++~\cite{li2026bfa++} estimates importance within and across camera views using offline annotations. These methods use estimated importance for pruning. TMSG instead uses token-wise future-feature prediction error as a self-supervised temporal-change signal to guide ECTR without removing tokens.

\paragraph{Contact-Sensing Integration in VLA Post-Training.}
Contact-sensing research spans tactile representation learning and multimodal fusion. VITaL~\cite{george2025vital} aligns visual and tactile encoders, UniVTAC~\cite{chen2026univtac} learns tactile representations with physical supervision, and 3D-ViTac~\cite{huang20243d} fuses both modalities in a unified 3D space. VLA methods further incorporate contact features into visual-language processing~\cite{zhang2026craft}: OmniVTLA~\cite{cheng2026omnivtla} uses a semantically aligned tactile encoder, Tactile-VLA~\cite{huang2025tactile} performs token-level fusion, and ForceVLA~\cite{yu2026forcevla} uses a top-1 token-choice MoE that varies expert assignment while routing every token. In contrast, our method processes all visual and tactile tokens through an always-on Shared Expert and selects a subset for additional Routed Expert processing.

\section{Method}

\begin{figure*}
\begin{center}
\includegraphics[width=\linewidth,trim=0 140 10 0,clip]{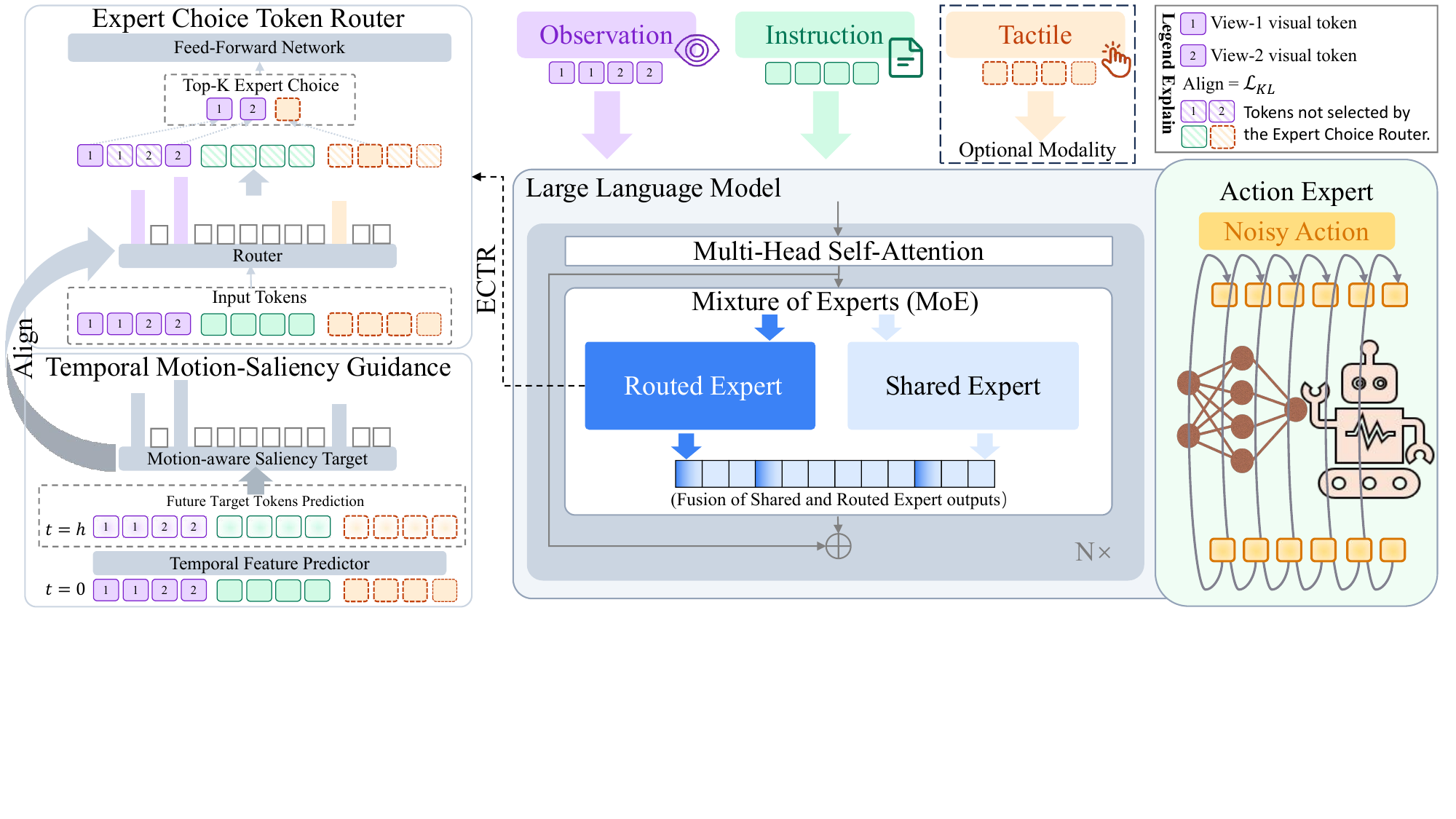} 
\end{center}
\caption{\textbf{Architecture of \ourmethod.}
\textbf{Center:} Each pretrained dense FFN is converted into an always-on Shared Expert and a capacity-limited Routed Expert. All multimodal tokens pass through the Shared Expert, while ECTR selects a subset for additional Routed Expert processing, after which the two outputs are combined.
\textbf{Left:} ECTR scores the multimodal token sequence and selects the top-$k$ tokens for Routed Expert processing. TMSG uses future-feature prediction to provide a training-only temporal-change target for routing.
\textbf{Right:} The resulting representations condition the Action Expert for action generation.}
\label{fig:architecture} 
\end{figure*}

\subsection{Problem Formulation}

\textbf{Multimodal Robot Manipulation.}
We consider a conditional policy $\pi_\theta$ that generates a robot
action $\mathbf{a}_t$ from multimodal context. Depending on the sensing
configuration, its inputs include a language instruction $\mathbf{l}$,
multi-view visual observations $\mathbf{o}_t$, proprioceptive states
$\mathbf{s}_t$, and an optional tactile observation $\mathbf{tc}_t$.
Here, $\mathbf{o}_t \in \mathbb{R}^{K \times 3 \times H \times W}$
denotes $K$ RGB images from external or robot-mounted cameras:
\begin{equation}
\label{eq:policy}
\pi_\theta(\mathbf{a}_t \mid \mathcal{X}_t), \quad
\mathcal{X}_t =
\{\mathbf{l}, \mathbf{o}_t, \mathbf{s}_t\}
\cup
\{\mathbf{tc}_t\}_{\mathrm{optional}} .
\end{equation}

\noindent For a given setting, the dataset
$\mathcal{D}=\{\tau_i\}_{i=1}^{n}$ contains $n$ expert trajectories
across $m$ tasks. Each trajectory spans a horizon $T_i$ and comprises
multimodal context-action pairs:
\begin{equation}
\tau_i = \{(\mathcal{X}_t,\mathbf{a}_t)\}_{t=1}^{T_i}.
\end{equation}

\subsection{Architecture Overview}
As illustrated in Fig.~\ref{fig:architecture}, \ourmethod converts each dense FFN layer of a pretrained VLA into an always-on Shared Expert and a capacity-limited Routed Expert, both initialized by copying the pretrained FFN weights. All tokens use the Shared Expert, and only visual and tactile tokens compete for the Routed Expert's Top-$k$ slots.

\subsection{From Dense to Sparse MoE VLA}

We adopt $\pi_{0.5}$~\cite{intelligence2025pi_05} as the dense VLA backbone. Following MoE upcycling~\cite{komatsuzaki2022sparse,he2024upcycling,li2024cumo,liu2024deepseek}, we replace each pretrained dense FFN with a Shared Expert $E_{\mathrm{sh}}$ and a Routed Expert $E_{\mathrm{rt}}$ by replicating its weights. 
For the hidden representation $\mathbf{h}_i$ of token $i$, the FFN output is
\begin{equation}
\label{eq:upcycling_compact}
\mathcal{F}(\mathbf{h}_i)
=
E_{\mathrm{sh}}(\mathbf{h}_i)
+
m_i^{\mathrm{rt}} g_i E_{\mathrm{rt}}(\mathbf{h}_i),
\end{equation}
where $m_i^{\mathrm{rt}}\in\{0,1\}$ indicates whether token $i$ is selected for Routed Expert processing, and $g_i\in(0,1)$ is its routing weight. The Shared Expert processes every token, including visual-language and tactile tokens, whereas only selected tokens receive additional processing from the Routed Expert. Experts are initialized from the dense FFN as $W_{\mathrm{sh}}^{\mathrm{init}}=W_{\mathrm{rt}}^{\mathrm{init}}=W^{\mathrm{dense}}$ and remain trainable during downstream post-training. With both experts initialized to the dense FFN $f$, Eq.~\ref{eq:upcycling_compact} initially returns $(1+g_i)f(\mathbf{h}_i)$ for selected tokens and $f(\mathbf{h}_i)$ otherwise. ECTR determines $m_i^{\mathrm{rt}}$ and $g_i$, as described in Sec.~\ref{sec:ectr}.

\subsection{Expert-Choice Token Router}
\label{sec:ectr}

Unlike conventional Mixture-of-Experts (MoE) methods that adopt \textit{token-choice} routing~\cite{shazeer2017outrageously,fedus2022switch,dai2024deepseekmoe}, where each token is assigned to a fixed number of experts, ECTR follows an \textit{expert-choice} strategy~\cite{zhou2022mixture} with a capacity factor $0<c\leq 1$. The Routed Expert therefore acts as a capacity-limited token selector, creating competition among tokens for additional expert processing.

Formally, given a sequence length $S$ and $N$ routed experts ($N=1$ in our design), each routed expert receives a budget of $k$ slots per sample:
\begin{equation}
\label{eq:capacity_clean}
k = \Big\lceil \tfrac{c\,S}{N}\Big\rceil \leq S .
\end{equation}
Since $k<S$, only a subset of tokens receives Routed Expert processing, allowing the additional expert capacity to be distributed non-uniformly across the sequence.

Concretely, let
$H=[\mathbf{h}_1,\ldots,\mathbf{h}_S]^\top\in\mathbb{R}^{S\times D}$
denote the encoded multimodal token sequence, and let $\mathcal{I}$ index the eligible visual and tactile tokens. The router selects its active set $\mathcal{T}$ from $\mathcal{I}$ and applies a sigmoid gate to each selected token.
\begin{equation}
\label{eq:route_clean}
z = H W_g \in \mathbb{R}^{S},\;
\mathcal{T} = \mathrm{TopK}_{i\in\mathcal{I}}(z_i,k),\;
g_i = \sigma\!\big(z_i\big).
\end{equation}
Here, $W_g$ is the router projection and $\sigma(\cdot)$ denotes the sigmoid function. The selection mask in Eq.~\ref{eq:upcycling_compact} is defined as
$m_i^{\mathrm{rt}}=\mathbf{1}[i\in\mathcal{T}]$.
The Routed Expert $E_{\mathrm{rt}}$ is applied only to the selected tokens and scaled by their corresponding gate values:
\begin{equation}
\label{eq:final_route_clean}
y^{\mathrm{route}}_{i} =
\begin{cases}
g_i\, E_{\mathrm{rt}}\big(\mathbf{h}_{i}\big),
& i \in \mathcal{T}, \\[2pt]
0, & \text{otherwise.}
\end{cases}
\end{equation}

ECTR therefore allocates the fixed Routed Expert budget to a selected subset of tokens, while unselected tokens receive no additional Routed Expert computation.

\subsection{Temporal Motion-Saliency Guidance}

We introduce \emph{Temporal Motion-Saliency Guidance (TMSG)}, a self-supervised feature-space signal that uses future-feature prediction error to guide ECTR. TMSG is applied to the final nine MoE layers using a single shared token-wise predictor. The equations below describe one guided layer; the resulting losses are averaged across guided layers, whose number is ablated in the experiments.

Let $H,H'\in\mathbb{R}^{S\times D}$ denote the multimodal token sequences at the current timestep $t=0$ and a future timestep $t=h$, respectively. We pair tokens by index within each sensor stream after identical preprocessing and encoding. A lightweight predictor $\phi$, parameterized by $\theta_\phi$, predicts future features from the stop-gradient current features:
$\hat{H}'=\phi\big(\operatorname{sg}(H)\big)$.
The temporal-change score of token $i$ is
\begin{equation}
\label{eq:saliency}
\delta(i)=
\operatorname{MSE}\big(
\hat{H}'_i,\operatorname{sg}(H'_i)
\big),
\end{equation}
with the reconstruction objective
$\mathcal{L}_{\mathrm{recon}}=\frac{1}{S}\sum_i\delta(i)$.
Imitation policies can be sensitive to spurious correlations~(de Haan et al.\ \citeyear{de2019causal}), while DreamVLA shows gains from predicting dynamic regions~\cite{dreamvla25}. TMSG uses prediction residuals as a soft routing cue because predictable background tends to yield smaller errors than motion or contact changes. The predictor can account for regular feature changes, including predictable camera motion.

For each sensor stream $s$, we apply token-wise softmax to the raw residuals and corresponding router scores to obtain $r_s=\operatorname{softmax}(\operatorname{sg}(\delta_s))$ and $q_s=\operatorname{softmax}(z_s)$. The routing loss sums the within-stream KL terms.
\begin{equation}
\label{eq:route_softmax}
\mathcal{L}_{\mathrm{route}}=\sum_s \operatorname{KL}(r_s\|q_s).
\end{equation}
Detaching $\delta$ prevents $\mathcal{L}_{\mathrm{route}}$ from updating the predictor. Future observations and the predictor are only for training.

\subsection{Training Objective}
\label{sec:objective}

The framework is trained with the joint objective
\begin{equation}
\label{eq:total_loss}
\mathcal{L} = \mathcal{L}_{\mathrm{act}} + \lambda_{\mathrm{route}}\,\mathcal{L}_{\mathrm{route}} + \lambda_{\mathrm{recon}}\,\mathcal{L}_{\mathrm{recon}},
\end{equation}
where $\mathcal{L}_{\mathrm{act}}$ is the action prediction objective, and $\lambda_{\mathrm{route}}$ and $\lambda_{\mathrm{recon}}$ are weighting hyperparameters. The stop-gradient operations ensure that $\mathcal{L}_{\mathrm{recon}}$ updates only $\theta_\phi$ and that $\mathcal{L}_{\mathrm{route}}$ does not backpropagate through the temporal-change target.

\noindent\textbf{Implementation Details.}
The supplementary material details the backbone and MoE upcycling,
temporal feature predictor, tactile encoding and tokenization, and
benchmark-specific training and hardware settings.

\section{Experiments}
\begin{figure*}
\begin{center}
\includegraphics[width=\linewidth,trim=0 265 0 0,clip]{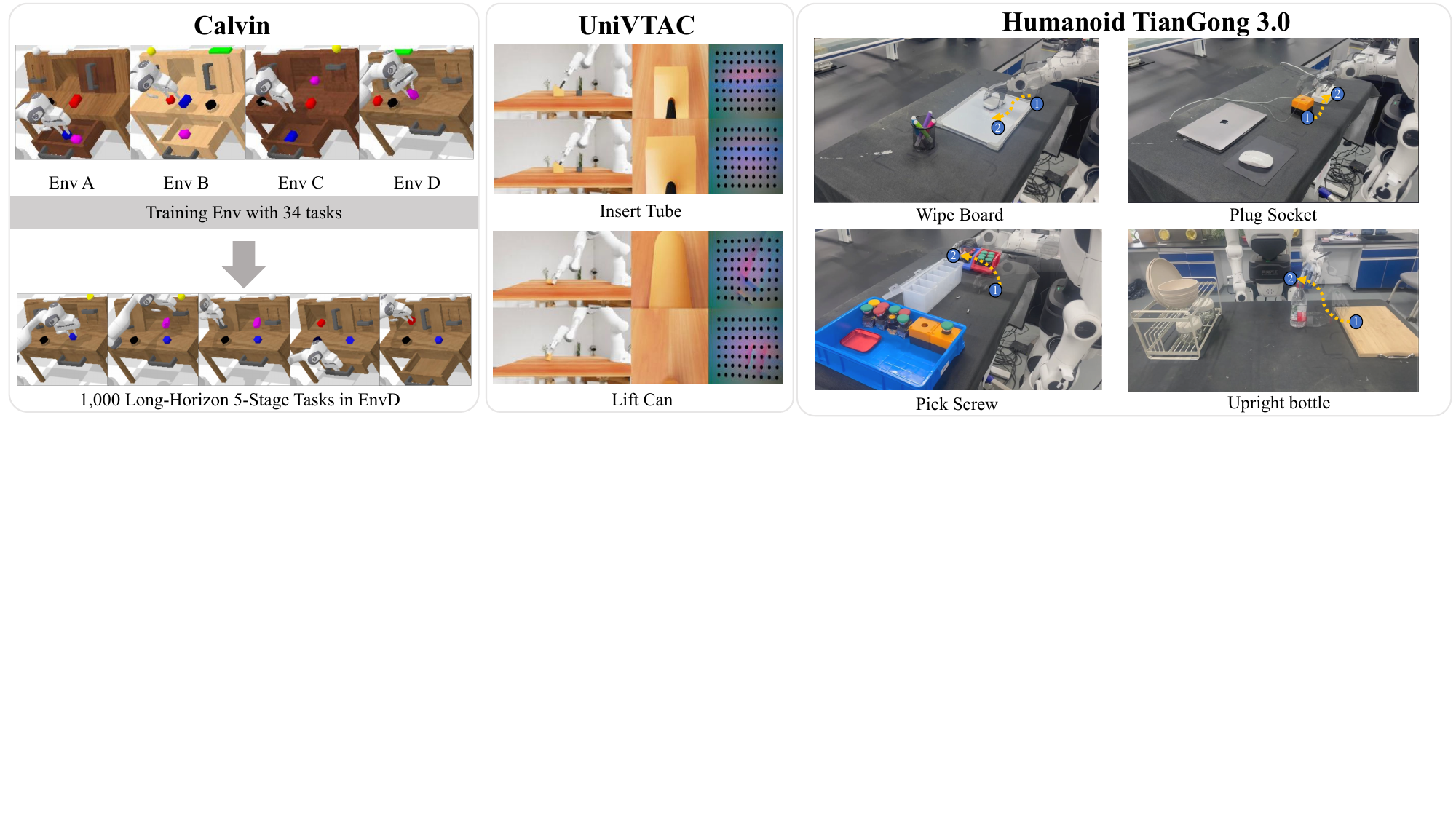} 
\end{center}
\caption{\textbf{Experiment Setup.} \textbf{Left}: CALVIN long-horizon simulation with vision-only observations. \textbf{Middle}: two examples from the eight contact-rich UniVTAC tasks, featuring multi-view visual and visuo-tactile observations. \textbf{Right}: four real-world manipulation tasks, including three contact-rich tasks and one geometry-centric task, on the TianGong 3.0 humanoid robot.}
\label{fig:envsetup} 
\end{figure*}

In this section, we address four questions: 
\textbf{$\mathcal{Q}_1$:} Does \ourmethod improve cross-environment long-horizon and visuo-tactile manipulation on simulation benchmarks? 
\textbf{$\mathcal{Q}_2$:} How does ECTR compare with token-choice, MoD-style, and compute-matched random routing? 
\textbf{$\mathcal{Q}_3$:} How do routing capacity, TMSG, and its supervision depth affect routing behavior and performance?
\textbf{$\mathcal{Q}_4$:} Does selective routing improve real-world humanoid manipulation with tactile sensing?

\subsection{Experiment Setup}
\paragraph{CALVIN Simulation.}
CALVIN~\cite{mees2022calvin} contains 34 language-conditioned manipulation tasks across four environments (A--D) (Fig.~\ref{fig:envsetup}, left). Under the standard $ABC\rightarrow D$ protocol, policies are post-trained on ABC and evaluated on 1,000 five-task sequences in unseen environment D. This vision-only multi-view benchmark tests selective routing for long-horizon control under cross-environment visual shift.

\paragraph{UniVTAC Simulation.}
UniVTAC~\cite{chen2026univtac} contains eight contact-rich tasks with third-person and wrist-camera views and two visuo-tactile sensors (Fig.~\ref{fig:envsetup}, middle). Under the official protocol, each task provides 50 training trajectories and 100 test rollouts. We evaluate vision-only and vision--tactile settings to test selective routing for multi-view perception and tactile integration during VLA post-training.

\paragraph{Real-World Humanoid Robot.}
We evaluate on the TianGong 3.0 humanoid robot with a head-mounted Orbbec Gemini 336 camera and second-generation BrainCo five-fingered hands with fingertip tactile sensors. Four tasks include three contact-rich tasks and one geometry-centric task requiring fine finger control (Fig.~\ref{fig:envsetup}, right). This setting tests \ourmethod's real-world transfer and tactile integration. Platform details appear in the supplementary material.

\begin{figure}[t]
\begin{center}
\includegraphics[width=\linewidth,trim=0 105 320 0,clip]{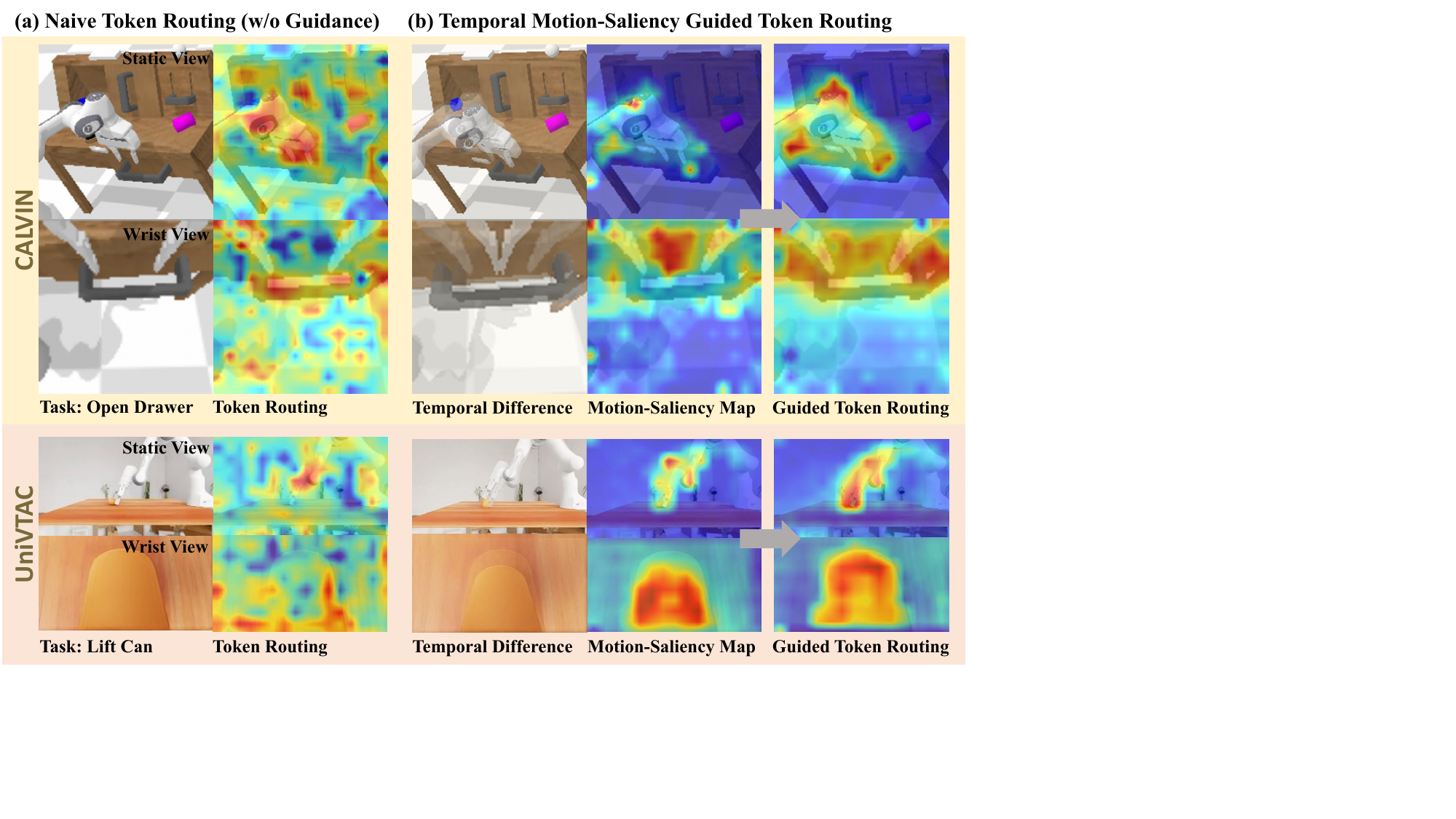} 
\end{center}
\caption{\textbf{Vision Token-routing visualization} on CALVIN (upper) and UniVTAC (bottom). (a) Unguided routing selects relevant and background tokens. (b) TMSG produces more concentrated routing scores around interaction-related regions. Warmer colors indicate higher scores.}
\label{fig:vis_saliency} 
\end{figure}

\begin{table*}[t]
\centering
{\small
\setlength{\tabcolsep}{3pt}
\begin{tabular*}{\textwidth}{
@{\extracolsep{\fill}}
cccccccc
@{}
}
\toprule
\multirow[c]{2}{*}{\textbf{Method}}
& \multirow[c]{2}{*}{\textbf{Protocol}}
& \multicolumn{5}{c}{\textbf{Tasks Completed in a Row}}
& \multirow[c]{2}{*}{\shortstack{\textbf{Avg.}\\\textbf{Len.}}} \\
\cmidrule(lr){3-7}
& & \textbf{1} & \textbf{2} & \textbf{3}
& \textbf{4} & \textbf{5} & \\
\midrule

RoboFlamingo~\cite{li2024vision}~\textcolor{gray}{(\textit{ICLR'24})}
& ABC$\rightarrow$D & 82.4 & 61.9 & 46.6 & 33.1 & 23.5 & 2.47 \\

OpenVLA~\cite{kim2024openvla}~\textcolor{gray}{{(\textit{CoRL'24})}}
& ABC$\rightarrow$D & 91.3 & 77.8 & 62.0 & 52.1 & 43.5 & 3.27 \\

$\pi_{0}$~\cite{black2024pi_0}~\textcolor{gray}{{(\textit{RSS'25})}}
& ABC$\rightarrow$D & 93.8 & 85.0 & 76.7 & 68.1 & 59.9 & 3.92 \\

ReconVLA~\cite{song2026reconvla}~\textcolor{gray}{{(\textit{AAAI'26})}}
& ABC$\rightarrow$D & 95.6 & 87.6 & 76.9 & 69.3 & 64.1 & 3.95 \\

MoDE~\cite{ICLR2025_2bfc4acb}~\textcolor{gray}{{(\textit{ICLR'25})}}
& ABC$\rightarrow$D & 96.2 & 88.9 & 81.1 & 71.8 & 63.5 & 4.01 \\

$\pi_{0.5}$~\cite{intelligence2025pi_05}~\textcolor{gray}{{(\textit{CoRL'25})}}
& ABC$\rightarrow$D & 94.2 & 88.7 & 85.7 & 83.2 & 79.5 & 4.31 \\

DreamVLA~\cite{dreamvla25}~\textcolor{gray}{{(\textit{NIPS'25})}}
& ABC$\rightarrow$D & 98.2 & 94.6 & 89.5 & 83.4 & 78.1 & 4.44 \\

FLOWER~\cite{reuss2025flower}~\textcolor{gray}{{(\textit{CoRL'25})}}
& ABC$\rightarrow$D & 99.4 & 95.8 & 90.7 & 84.9 & 77.8 & 4.53 \\

\midrule
\ourmethod w/o temporal motion-saliency guidance
& ABC$\rightarrow$D & 98.9 & 94.6 & 91.0 & 87.5 & 82.0 & 4.54 \\

\ourmethod~(Ours)
& ABC$\rightarrow$D & 98.9 & 95.7 & 92.8 & 89.7 & 84.2 & \textbf{4.61} \\
\bottomrule
\end{tabular*}
}
\caption{CALVIN $ABC\rightarrow D$ results. For our dense $\pi_{0.5}$
and both \ourmethod variants, average sequence length (Avg.\ Len.) is $\sum_{k=1}^{5}\mathrm{SR}_k/100$,
where $\mathrm{SR}_k$ is the success rate (\%) for at least $k$ tasks on
the same 1,000 equally weighted sequences.}
\label{tab:calvin_main_result}
\end{table*}

\begin{table*}[t]
\centering
\small
\setlength{\tabcolsep}{3pt}
\begin{tabular*}{\textwidth}{
@{\extracolsep{\fill}}
ccccccccccc
@{}
}
\toprule
\multirow[c]{2}{*}{\textbf{Setting}}
& \multirow[c]{2}{*}{\textbf{Method}}
& \textbf{Lift}
& \textbf{Pull-out}
& \textbf{Lift}
& \textbf{Put Bottle}
& \textbf{Insert}
& \textbf{Insert}
& \textbf{Insert}
& \textbf{Grasp}
& \textbf{Avg.} \\
& & \textbf{Bottle}
& \textbf{Key}
& \textbf{Can}
& \textbf{in Shelf}
& \textbf{Hole}
& \textbf{HDMI}
& \textbf{Tube}
& \textbf{Classify}
& \textbf{Success} \\
\midrule

\multirow[c]{3}{*}{
    \shortstack[c]{\textit{Vision-Only}\\\textit{Setting}}
}
& ACT~\cite{zhao2023learning}
& 42.0 & 28.0 & 20.0 & \underline{28.0}
& 19.0 & \underline{15.0}
& 45.0 & 50.0 & 30.9 \\

& $\pi_{0.5}$
& \underline{49.0} & \underline{30.0} & \underline{34.0} & 25.0
& \underline{37.0} & \underline{15.0}
& \underline{58.0} & \underline{60.0}
& \underline{38.5} \\

& \ourmethod~(Ours)
& \textbf{62.0} & \textbf{34.0} & \textbf{36.0} & \textbf{33.0}
& \textbf{55.0} & \textbf{16.0}
& \textbf{65.0} & \textbf{63.0}
& \textbf{45.5} \\

\midrule

\multirow[c]{4}{*}{
    \shortstack[c]{\textit{Vision--Tactile}\\\textit{Setting}}
}
& VITaL~\cite{george2025vital}
& \underline{72.0} & \textbf{47.0} & 8.0 & 32.0
& 25.0 & 6.0 & 34.0 & \textbf{100.0}
& 40.5 \\

& ACT+tactile
& 71.0 & \underline{46.0} & \underline{29.0} & 31.0
& 24.0 & \textbf{28.0}
& 56.0 & \underline{99.0}
& \underline{48.0} \\

& $\pi_{0.5}$+tactile$^\ast$
& 57.0 & 41.0 & 23.0 & \underline{41.0}
& \underline{45.0} & 10.0
& \underline{66.0} & 96.0
& 47.4 \\

& \ourmethod~(Ours)
& \textbf{75.0} & \underline{46.0} & \textbf{39.0} & \textbf{45.0}
& \textbf{63.0} & \underline{22.0}
& \textbf{71.0} & 98.0
& \textbf{57.4} \\
\bottomrule
\end{tabular*}
\caption{UniVTAC success rates (\%) across eight tasks in vision-only and
vision--tactile settings. The $\pi_{0.5}$+tactile$^\ast$ baseline follows
Tactile-VLA's token-fusion design. Boldfaced and underlined values denote
the best and second-best results per setting.}
\label{tab:univtac_results}
\end{table*}

\subsection{$\mathcal{Q}_1$: Simulation Benchmark Performance}
\paragraph{Long-Horizon Manipulation on CALVIN.}
\noindent\textbf{(\textit{i}) Overall performance and generalization.}
On CALVIN $ABC\rightarrow D$, \ourmethod raises average sequence length from 4.31 to 4.61 and five-task success from 79.5\% to 84.2\% over dense $\pi_{0.5}$, leading across horizons of three to five tasks (Table~\ref{tab:calvin_main_result}).
\noindent\textbf{(\textit{ii}) Contribution of TMSG.}
Removing TMSG yields an Avg. Len. of 4.54, which remains above the dense baseline at 4.31, indicating that ECTR accounts for most of the improvement. Adding TMSG further increases the Avg. Len. to 4.61 and improves success rates for completion horizons of two to five tasks. These results show that temporal-change guidance provides an incremental benefit on top of ECTR and are consistent with more focused allocation of the routed-expert budget.
\noindent\textbf{(\textit{iii}) Routing visualization.}
On \textit{Open Drawer}, unguided routing scores the gripper and handle highly and also selects background tokens. TMSG concentrates scores near the gripper (Fig.~\ref{fig:vis_saliency}, upper).

\paragraph{Multimodal Visuo-Tactile Manipulation on UniVTAC.}
\noindent\textbf{(\textit{i}) Controlled tactile encoder.}
To isolate token integration from tactile representation learning, both the reproduced $\pi_{0.5}$+tactile baseline and \ourmethod use the same UniVTAC-pretrained ResNet-18 tactile encoder~\cite{he2016deep} and process all multimodal tokens through an always-on FFN pathway. \ourmethod additionally uses ECTR to select tokens for Routed Expert processing.
\noindent\textbf{(\textit{ii}) Aggregate performance.}
As shown in Table~\ref{tab:univtac_results}, vision-only \ourmethod improves average success from 38.5\% to 45.5\% and outperforms $\pi_{0.5}$ on all eight tasks. With tactile input, it reaches 57.4\%, exceeding the matched $\pi_{0.5}$+tactile baseline and ACT+tactile by 10.0 and 9.4 points, respectively. Tactile input further improves \ourmethod by 11.9 points.
\noindent\textbf{(\textit{iii}) Effect of Selective Additional Processing.}
Direct tactile fusion reduces success on \textit{Lift Can} from 34.0\% to 23.0\% and on \textit{Insert HDMI} from 15.0\% to 10.0\%. In contrast, tactile-augmented \ourmethod reaches 39.0\% and 22.0\%, respectively, and outperforms the matched baseline on all eight tasks. These results support selective additional processing over dense tactile fusion.
\noindent\textbf{(\textit{iv}) Routing Visualization.}
The UniVTAC maps in Fig.~\ref{fig:vis_saliency} (bottom) mirror CALVIN, with TMSG concentrating routing around interaction regions.

\subsection{$\mathcal{Q}_2$: Comparison of FFN Routing Paradigms}

\noindent\textbf{(\textit{i}) Controlled Setup.}
All variants use the same dense $\pi_{0.5}$ initialization, training data, and optimization settings. Random-$k$ matches ECTR's Shared--Routed architecture and capacity but uniformly samples $k$ tokens at each layer instead of using learned Top-$k$ selection. ECTR excludes TMSG. Table~\ref{tab:paradigm} reports activated FFN compute relative to the dense baseline.
\noindent\textbf{(\textit{ii}) Effect of Removing the Always-On Pathway.}
The MoD-style variants, adapted from Mixture-of-Depths~\cite{raposo2024mixture}, remove the Shared Expert so that only a fraction $c$ of tokens receive FFN processing. Increasing $c$ from 0.25 to 0.50 raises Avg. Len. from 2.552 to 3.922, still below the dense baseline of 4.313. This result supports retaining full-sequence FFN processing alongside selective routing.
\noindent\textbf{(\textit{iii}) Selective Allocation versus Additional Computation.}
Token-Choice Top-1 and Top-2 achieve Avg. Len. values of 4.348 and 4.368, only marginally above the dense baseline. Random-$k$ reaches 4.389 with $1.25\times$ FFN compute, slightly exceeding Top-2 despite its $2.00\times$ compute, showing that additional computation alone does not ensure better performance. With matched Shared--Routed architecture and $1.25\times$ budget, ECTR reaches 4.540, supporting learned token selection beyond architecture and compute.
On tactile UniVTAC, ECTR without TMSG reaches 54.3\%, compared with 48.6\% for compute-matched Random-$k$ and 49.1\% for Top-2 Token Choice at $2.00\times$ activated FFN compute. All three use the same number of expert parameters.

\begin{table}[t]
\centering
{\small
\setlength{\tabcolsep}{3pt}
\begin{tabular*}{\columnwidth}{
@{\extracolsep{\fill}}
lcc
@{}
}
\toprule
\textbf{Method}
& \textbf{FFN Comp.}
& \textbf{Avg. Len. $\uparrow$} \\
\midrule
Dense VLA ($\pi_{0.5}$)
& $1.00\times$ & 4.313 \\

MoD-style FFN (No Shared, $c=0.25$)
& $0.25\times$ & 2.552 \\

MoD-style FFN (No Shared, $c=0.50$)
& $0.50\times$ & 3.922 \\

Top-1 Token Choice
& $1.00\times$ & 4.348 \\

Top-2 Token Choice
& $2.00\times$ & 4.368 \\

Random-$k$ Routing (Shared, $c=0.25$)
& $1.25\times$ & 4.389 \\

\midrule
ECTR (Ours)
& $1.25\times$ & \textbf{4.540} \\
\bottomrule
\end{tabular*}
}
\caption{FFN routing comparison on CALVIN $ABC\rightarrow D$.
FFN Comp.\ is activated FFN compute relative to the dense baseline, excluding attention and routing. Random-$k$ and ECTR share $1.25\times$ compute; ECTR excludes TMSG.}
\label{tab:paradigm}

\end{table}

\subsection{$\mathcal{Q}_3$: Routing Capacity and TMSG Ablations}
\begin{figure}[t]
\centering
\includegraphics[width=\linewidth]{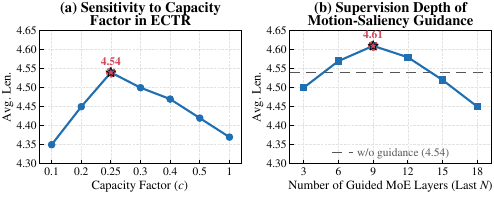} 

\caption{\textbf{Ablation of ECTR capacity and TMSG supervision depth on CALVIN $ABC\rightarrow D$.}
(a) ECTR achieves the best performance at $c=0.25$.
(b) TMSG performs best when applied to the final 9 MoE layers.}
\label{fig:ablation_capacity_layers} 

\end{figure}

\paragraph{Sensitivity to the ECTR Capacity Factor.}
As shown in Fig.~\ref{fig:ablation_capacity_layers}(a), performance peaks at $c=0.25$ and decreases at smaller or larger capacities. A smaller $c$ may cover too few action-relevant tokens, whereas a larger $c$ weakens competition and spends capacity on less relevant tokens.
\paragraph{Effect of TMSG Supervision Depth.}
All 18 PaliGemma Transformer layers~\cite{beyer2024paligemma} are upcycled into MoE layers. As shown in Fig.~\ref{fig:ablation_capacity_layers}(b), supervising the final 3 layers yields an Avg. Len. of 4.50, below the unguided ECTR baseline of 4.54. Performance peaks at 4.61 over the final 9 layers but drops to 4.45 when supervising all 18 layers. Too few supervised layers may provide insufficient guidance, whereas full-depth supervision may overemphasize temporal change over static action-relevant context. The final 9 layers provide the best balance. Adding TMSG raises tactile success from 54.3\% to 57.4\% on UniVTAC and from 55.0\% to 62.5\% on the real-world tasks. The supplement reports the full controls, inference measurements, and routing visualizations.

\subsection{$\mathcal{Q}_4$: Real-World Humanoid Deployment}

\paragraph{Task Setup and Baselines.}
We evaluate four tasks using 100 demonstrations per task for post-training and 20 trials per task and configuration. These include three contact-rich tasks (\textit{Wipe Board}, \textit{Plug Socket}, and \textit{Upright Bottle}) and one geometry-centric precision task (\textit{Pick Screw}). We compare vision-only $\pi_{0.5}$ and \ourmethod with their tactile-augmented counterparts. All configurations use the same pretrained $\pi_{0.5}$ checkpoint, data, and optimization settings. Both tactile variants embed tactile tokens into the multimodal sequence and retain an always-on FFN for all tokens. The $\pi_{0.5}$ + Tactile baseline follows Tactile-VLA's token-fusion design~\cite{huang2025tactile}, while \ourmethod additionally allocates Routed Expert processing across visual and tactile tokens via ECTR.

\begin{figure}
\begin{center}
\includegraphics[width=\linewidth]{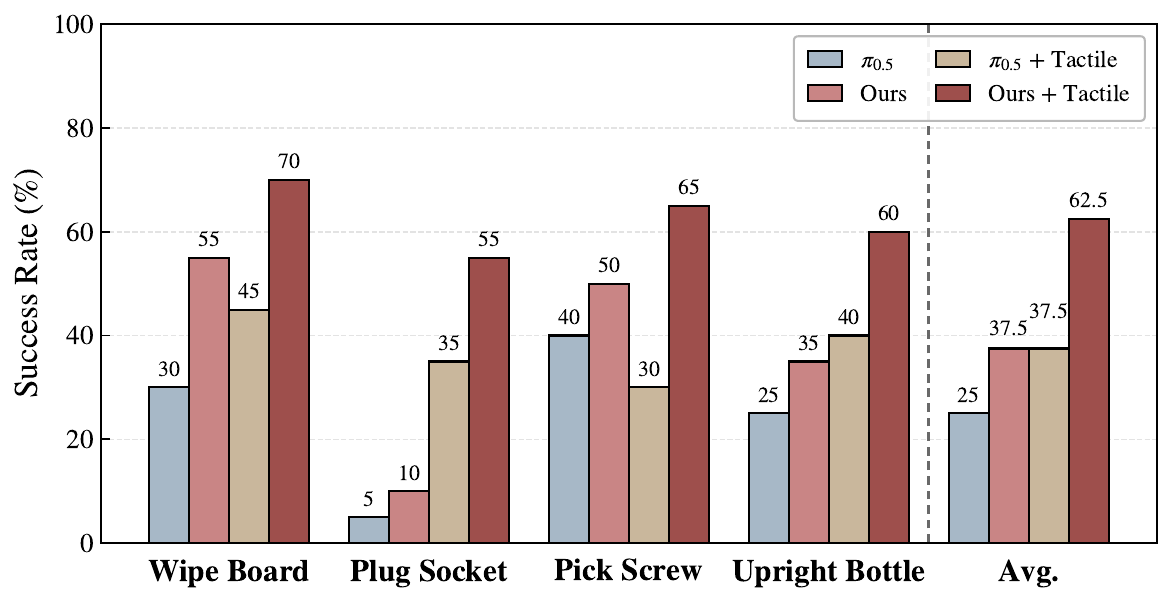} 
\end{center}
\caption{\textbf{Real-world humanoid manipulation results.}
Success rates of $\pi_{0.5}$ and \ourmethod with and without tactile input across four tasks from 20 trials per configuration and task. Avg. denotes the mean success rate across tasks.}
\label{fig:realworld_success_bar} 
\end{figure}

\paragraph{Results and Analysis.}
\noindent\textbf{(\textit{i}) Overall Performance.}
As shown in Fig.~\ref{fig:realworld_success_bar}, \ourmethod + Tactile performs best on all four tasks, averaging 62.5\%. Vision-only \ourmethod increases average success from 25.0\% to 37.5\%, while direct tactile fusion also reaches 37.5\%. \ourmethod + Tactile therefore improves over both configurations by 25.0 percentage points.
\noindent\textbf{(\textit{ii}) Task-Dependent Tactile Utility.}
On the contact-rich \textit{Plug Socket} task, direct tactile fusion increases success from 5.0\% to 35.0\%, while \ourmethod + Tactile reaches 55.0\%. On the geometry-centric \textit{Pick Screw} task, direct fusion instead reduces performance from 40.0\% to 30.0\%, whereas vision-only and tactile-augmented \ourmethod achieve 50.0\% and 65.0\%, respectively. This contrast shows that tactile utility varies across tasks.
\noindent\textbf{(\textit{iii}) Effect of Selective Additional Processing.}
Both tactile variants share the same tactile observations, MLP tokenizer, and base fusion pathway, isolating the effect of selective Routed Expert processing. \ourmethod outperforms direct fusion on all four tasks and avoids its degradation on \textit{Pick Screw}, supporting selective additional processing as a complement to tactile fusion.



\section{Conclusion}
We presented \ourmethod, an Expert-Choice MoE that retains an always-on Shared Expert for the complete multimodal sequence while ECTR allocates a fixed Routed Expert budget to selected tokens. TMSG guides routing using token-wise future-feature prediction error as a self-supervised temporal-change signal. Across CALVIN, UniVTAC, and four real-world humanoid tasks, \ourmethod improves vision-only and tactile-augmented manipulation. Controlled comparisons support both the always-on pathway and learned token selection: ECTR outperforms compute-matched random routing and higher-compute Top-2 routing.

\paragraph{Limitations and Future Work.}
Our experiments cover only sparse-upcycling post-training; pretraining-scale routing remains untested. TMSG treats temporal change as an action-relevance proxy and may underrepresent static relevant context. Future work should study VLA pretraining, action- or contact-aware guidance, and adaptive capacities across diverse sensory configurations.


\section*{Acknowledgments}
We thank the platform and data collection teams at the Beijing Innovation Center of Humanoid Robotics for supporting the Tiangong~3.0 platform, collecting demonstrations for our real-world experiments, and providing computing resources.

\bibliography{aaai2027}

\onecolumn
\appendix
\section*{Supplementary Material}

\section{Implementation Details}

\subsection{VLA Backbone and MoE Upcycling}

This subsection supplements the architecture description in the main
paper with the backbone and sparse-upcycling settings. Starting from the
pretrained $\pi_{0.5}$ checkpoint, we upcycle all 18 PaliGemma~\cite{beyer2024paligemma} FFNs into
Shared and Routed Experts. Table~\ref{tab:impl_upcycling} distinguishes
FFN parameter capacity from activated computation: expert duplication
doubles the FFN parameters, while the capacity-limited Routed Expert
processes only a fraction of the tokens.

\begin{table}[H]
\centering
{\small
\setlength{\tabcolsep}{4pt}
\begin{tabular}{lcc}
\toprule
\textbf{Item} & \textbf{Dense VLA} & \textbf{\ourmethod} \\
\midrule
Backbone & $\pi_{0.5}$ & $\pi_{0.5}$ \\
Layers & 18 & 18 \\
Upcycled FFNs & 0 & 18 \\
FFN branches & 1 Dense & 1 Shared + 1 Routed \\
Initialization & Pretrained & Both copied \\
Base path & Dense (all) & Shared (all) \\
Extra path & None & Routed (Top-$k$) \\
Router & None & ECTR + Sigmoid \\
Capacity & None & $c=0.25$ \\
FFN parameters & $1.00\times$ & $2.00\times$ \\
Activated FFN compute & $1.00\times$ & $1.25\times$ \\
\bottomrule
\end{tabular}
}
\caption{Backbone and MoE upcycling configuration. FFN parameters count
the stored expert weights, whereas activated compute reflects the tokens
processed during a forward pass. ECTR selects
$k=\lceil0.25S\rceil$ tokens per layer. Compute excludes attention and
routing overhead.}
\label{tab:impl_upcycling}
\end{table}

\subsection{Temporal Feature Predictor ($\phi$)}

A shared token-wise MLP predicts future token features and uses the
prediction residual as temporal-change guidance for ECTR. The predictor
is not intended for high-fidelity future reconstruction. It only needs
to capture predictable temporal structure, such that changing or less
predictable tokens tend to retain larger residuals. TMSG uses these
relative residuals as soft routing guidance rather than direct
token-importance labels.

\begin{table}[H]
\centering
{\small
\setlength{\tabcolsep}{4pt}
\begin{tabular*}{\textwidth}{@{\extracolsep{\fill}}llll@{}}
\toprule
\textbf{Item} & \textbf{Setting}
& \textbf{Item} & \textbf{Setting} \\
\midrule
Architecture & 2-layer MLP (SiLU)
& Dimensions & $2048\rightarrow2048\rightarrow2048$ \\

Input & $\operatorname{sg}(H)$
& Target & $\operatorname{sg}(H')$ \\

Objective & Token-wise MSE
& Output & Temporal-change score $\delta$ \\

Sharing & One predictor across final 9 layers
& Optimization & Updated by $\mathcal{L}_{\mathrm{recon}}$ only \\
\bottomrule
\end{tabular*}
}
\caption{Temporal feature predictor used by TMSG. Future observations and
the predictor are required only during training and introduce no inference
overhead.}
\label{tab:impl_predictor}
\end{table}

\begin{figure}[t]
\centering
\includegraphics[width=\linewidth,trim=0 30 0 0,clip]
{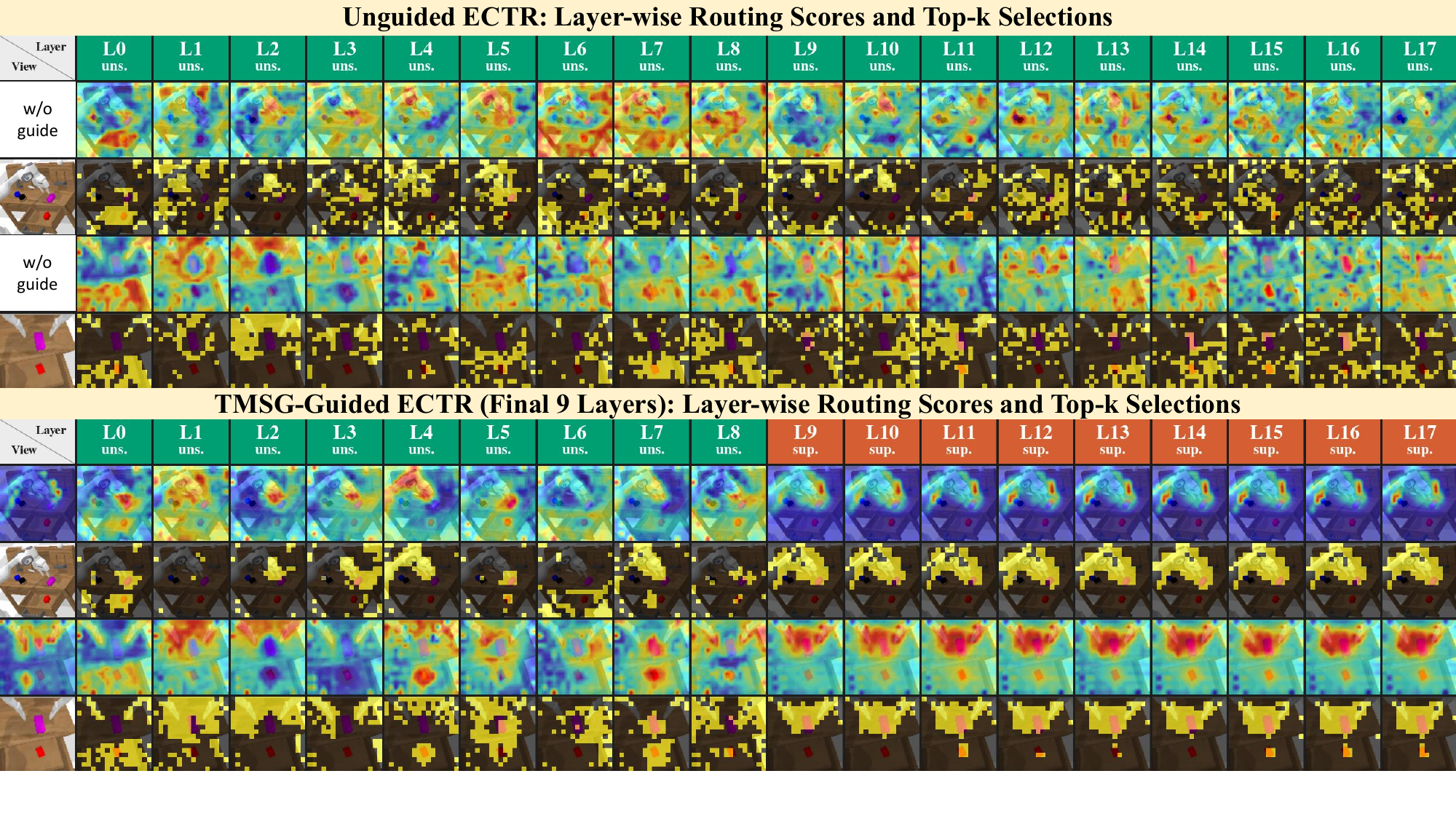}
\caption{Layerwise routing visualization for the \textbf{vision-only multiview CALVIN} \textit{Push Pink Block} task. Columns show layers 0 through 17, with routing-score heatmaps and Top-$k$ patch selections for the static
and wrist camera views. The upper panel shows unguided ECTR, while the lower panel uses TMSG on the final nine layers. Red layer headers mark layers directly supervised by TMSG. The supervised layers concentrate more consistently on the interaction between the robot and block while selecting fewer background patches.}
\label{app_fig:calvin_tmsg_layer18_vis}
\end{figure}

\subsection{Tactile Encoding and Tokenization}

The tactile observations in UniVTAC and the real-world platform have
different formats, but both are mapped to the VLA hidden dimension as
single tactile tokens.

\paragraph{UniVTAC.}
Visual observations are processed by the pretrained VLA visual encoder.
For tactile images, we use the UniVTAC-pretrained ResNet-18 tactile
encoder shared by the tactile baseline and \ourmethod. Its pooled feature
is projected to the VLA hidden dimension, producing one token for each
tactile observation.

\subsection{Training Hyperparameters}

All variants within each benchmark use the same pretrained $\pi_{0.5}$
initialization, training data, and optimization settings.
Table~\ref{tab:training_hyperparameters} summarizes the dataset-specific
settings. Action chunk lengths follow the corresponding baseline
protocols to ensure matched prediction horizons. We set the TMSG future
offset $h$ equal to the action chunk length, aligning its temporal target
with the action-prediction timescale.

\begin{table}[H]
\centering
{\small
\setlength{\tabcolsep}{3pt}
\begin{tabular}{lccc}
\toprule
\textbf{Item} & \textbf{CALVIN} & \textbf{UniVTAC} & \textbf{Real-World} \\
\midrule
Training data & ABC split & 50/task & 100/task \\
Epochs & 1 & 12 & 5 \\
Action chunk length & 10 & 20 & 50 \\
Future offset $h$ & 10 & 20 & 50 \\
Optimizer & \multicolumn{3}{c}{AdamW} \\
Learning rate & \multicolumn{3}{c}{$2.5\times10^{-5}$} \\
Loss weights & \multicolumn{3}{c}{$\lambda_{\mathrm{route}}=0.1,\;
\lambda_{\mathrm{recon}}=1.0$} \\
Global batch & \multicolumn{3}{c}{256} \\
GPU hardware & \multicolumn{3}{c}{16 NVIDIA A100 GPUs} \\
Random seed & \multicolumn{3}{c}{1000} \\
\bottomrule
\end{tabular}
}
\caption{Dataset-specific training settings. For UniVTAC and the
real-world experiments, training data denote trajectories per task. The
global batch size is distributed across 16 GPUs.}
\label{tab:training_hyperparameters}
\end{table}

\section{Additional Experimental Visualizations and Details}

\subsection{Layerwise Routing Visualization on Vision-Only Multiview CALVIN}
To examine how TMSG affects token routing in the vision-only multiview setting, we compare unguided ECTR with the final-nine-layer TMSG configuration selected in the main experiments. Fig.~\ref{app_fig:calvin_tmsg_layer18_vis} visualizes routing scores and Top-$k$ selections across all 18 layers for the static and wrist camera views on the CALVIN~\cite{mees2022calvin} \textit{Push Pink Block} task. Without TMSG, ECTR attends to the pink block in some layers but also selects tokens from surrounding objects and background regions. When TMSG supervises layers 9 through 17, routing concentrates more consistently on the interaction between the robot and object, particularly the pink block in the wrist camera view, with fewer background selections. Although these layers share the same TMSG objective, they retain distinct token-selection patterns, consistent with KL-based soft guidance aligning routing distributions without imposing identical hard selections. Layers 0 through 8 receive no direct TMSG supervision, but some of their selections in the TMSG-trained model also appear more concentrated than those of unguided ECTR. Overall, the comparison is consistent with TMSG improving the spatial focus of ECTR while preserving layer-specific routing behavior.

\subsection{Layerwise Routing Visualization on Vision-Only UniVTAC}
\begin{figure}[t]
\centering
\includegraphics[width=\linewidth,trim=0 200 0 0,clip]
{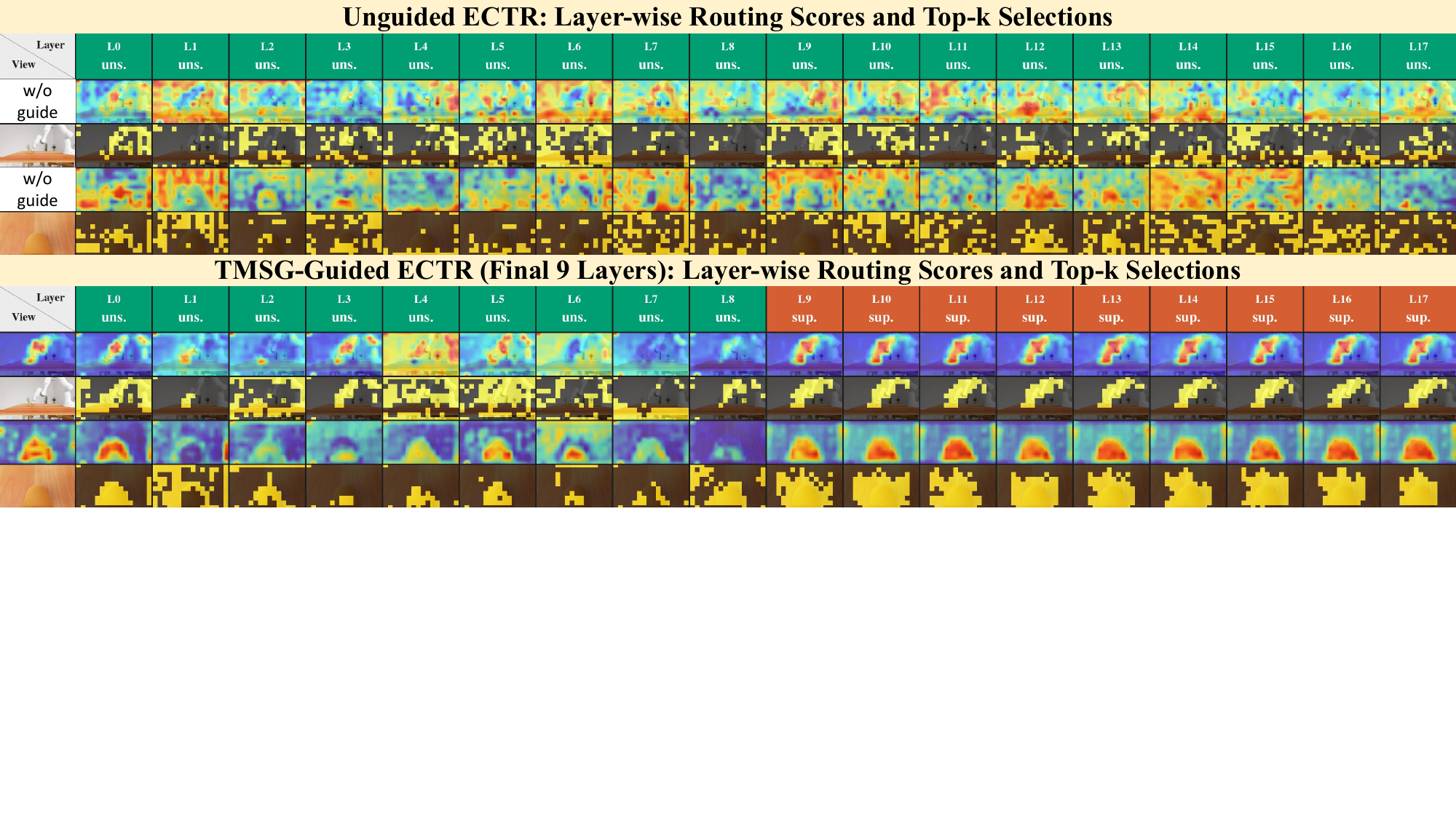}
\caption{Layerwise routing visualization for the \textbf{vision-only UniVTAC}
\textit{Lift Can} task. Columns show layers 0 through 17, with
routing-score heatmaps and Top-$k$ patch selections for the third-person
and wrist camera views. The upper panel shows unguided ECTR, while the
lower panel applies TMSG to the final nine layers. Red layer headers mark
layers directly supervised by TMSG. The supervised layers concentrate
more consistently on the manipulated can and interaction region while
selecting fewer background patches.}
\label{app_fig:univtac_tmsg_layer18_vision_only_vis}
\end{figure}

We further examine whether the routing behavior observed on CALVIN extends to a different benchmark and camera configuration. Fig.~\ref{app_fig:univtac_tmsg_layer18_vision_only_vis} visualizes routing scores and Top-$k$ selections across all 18 layers for the third-person and wrist camera views on the UniVTAC~\cite{chen2026univtac} \textit{Lift Can} task. Unguided ECTR attends to the manipulated can in some layers, but its selections remain dispersed across surrounding objects and background regions. With TMSG applied to the final nine layers, routing becomes more consistently concentrated around the can and the robot-object interaction region in both views, with fewer background selections. The supervised layers retain distinct selection patterns, consistent with TMSG providing soft distributional guidance rather than fixed token labels. As on CALVIN, some earlier unsupervised layers also exhibit more structured routing. The similar behavior across two benchmarks and different visual configurations suggests that TMSG's effect is not specific to a particular environment or task.

\subsection{Layerwise Routing Visualization on Vision-Tactile UniVTAC}

\begin{figure}[t]
\centering
\includegraphics[width=\linewidth,trim=0 145 0 0,clip]
{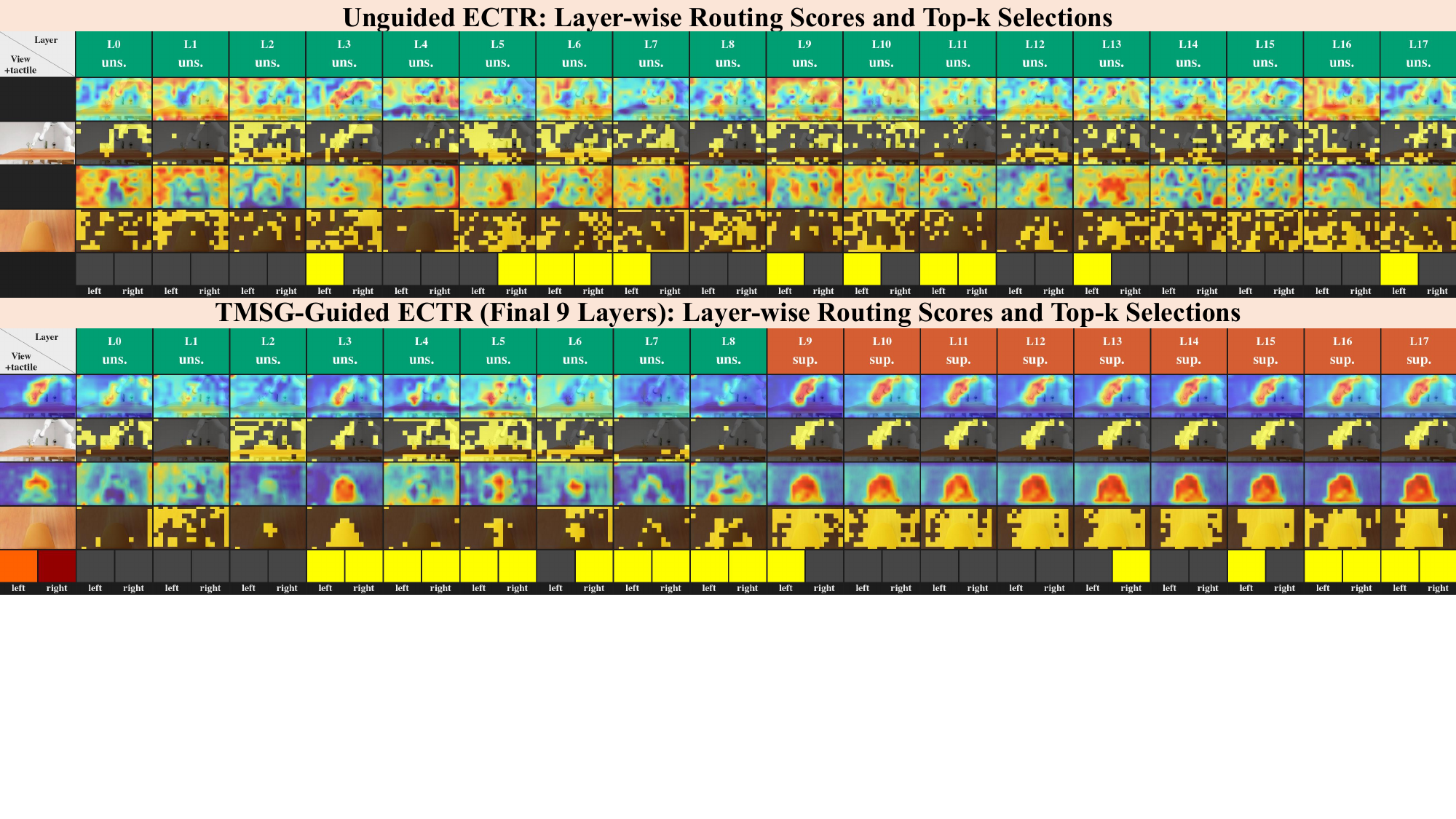}
\caption{Layerwise routing visualization for the vision-tactile UniVTAC
\textit{Lift Can} task. The visual rows show routing-score heatmaps and
Top-$k$ patch selections, while the tactile rows show the two tokens
corresponding to the left and right gripper sensors. The upper panel shows
unguided ECTR, and the lower panel applies TMSG to the final nine layers.
Red layer headers mark layers directly supervised by TMSG. TMSG increases
the selection of tactile tokens while preserving the main visual focus on
the manipulated object and interaction region.}
\label{app_fig:univtac_tmsg_layer18_vision_tactile_vis}
\end{figure}

We extend the vision-only analysis by adding tactile observations to the
UniVTAC~\cite{chen2026univtac} \textit{Lift Can} task. Each tactile
observation is represented by two tokens, corresponding to the left and
right gripper sensors. Figure~\ref{app_fig:univtac_tmsg_layer18_vision_tactile_vis}
shows their routing behavior together with the visual tokens. Under
unguided ECTR, the tactile tokens generally receive lower routing scores
and are selected in fewer layers. With TMSG, they are selected more
frequently in the supervised layers, suggesting that temporal guidance
increases routing toward contact-related tactile information. Meanwhile,
the principal visual selections remain concentrated around the
manipulated object and interaction region, without an obvious disruption
to the visual routing pattern. This comparison suggests that TMSG can
incorporate tactile cues while retaining meaningful visual token
selection under the shared routing budget.

\subsection{Routing Allocation Before and During Contact}
On UniVTAC \textit{Lift Can}, we pool routed-token counts from sampled
pre-contact and contact frames across 50 evaluation rollouts and the
final nine guided layers. For each stage, a modality's share is its
fraction of all selected tokens. Random-$k$ samples uniformly from
eligible tokens, so its expected shares follow the input token counts.

\begin{table}[t]
\centering
\begin{tabular}{lrrr}
\toprule
Setting & Static view (\%) & Wrist view (\%) & Tactile (\%) \\
\midrule
Random-$k$ expectation & 49.8 & 49.8 & 0.4 \\
Before contact & 56.0 & 44.0 & 0.0 \\
During contact & 43.4 & 55.0 & 1.6 \\
\bottomrule
\end{tabular}
\caption{Shares of selected tokens on the UniVTAC \textit{Lift Can} task.
During contact, the tactile share is about four times the random expectation.}
\label{tab:lift_can_routing_shares}
\end{table}

\subsection{Real-World Setup}
\label{app:real_world_setup}
\begin{figure}[H]
\centering
\includegraphics[width=0.5\linewidth,trim=0 320 570 0,clip]{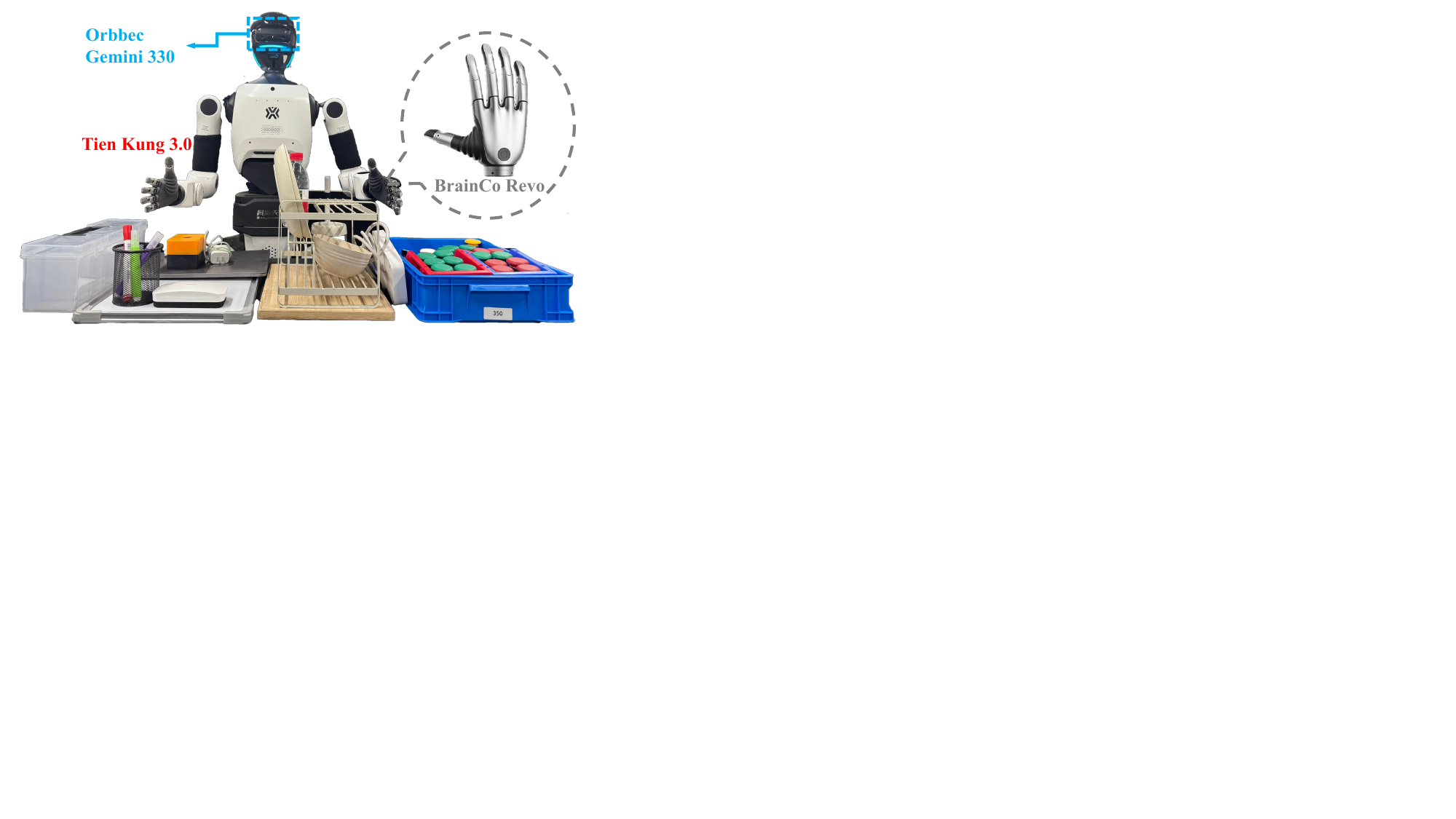}
\caption{\textbf{Real-world humanoid setup.}
The TianGong 3.0 humanoid uses a head-mounted Orbbec camera for visual observations and BrainCo five-fingered dexterous hands with fingertip tactile sensing. The surrounding workspace contains the objects used in the four real-world manipulation tasks.}
\label{app_fig:real_world_setup}
\end{figure}

Our platform is the TianGong 3.0 humanoid robot equipped with a
head-mounted Orbbec Gemini 336 camera and two second-generation BrainCo
five-fingered dexterous hands with array-based fingertip tactile sensors
(Fig.~\ref{app_fig:real_world_setup}). We evaluate four tabletop
manipulation tasks: \textit{Wipe Board}, \textit{Plug Socket},
\textit{Upright Bottle}, and \textit{Pick Screw}. The first three involve
contact-rich interaction, while \textit{Pick Screw} emphasizes precise
visual localization and fine finger control. Each method is evaluated
over 20 independent trials per task.

\subsection{Additional Tactile Controls and Inference Cost}
Table~\ref{tab:rebuttal_tactile_controls} reports tactile success rates averaged across tasks. On UniVTAC, the four routed variants use the same number of expert parameters.

\begin{table}[t]
\centering
\begin{tabular}{lccc}
\toprule
Method & UniVTAC FFN compute & UniVTAC (\%) & Real world (\%) \\
\midrule
Dense baseline & $1.00\times$ & 47.4 & 37.5 \\
Top-2 Token Choice & $2.00\times$ & 49.1 & --- \\
Random-$k$ routing & $1.25\times$ & 48.6 & --- \\
\ourmethod w/o TMSG & $1.25\times$ & 54.3 & 55.0 \\
\ourmethod & $1.25\times$ & 57.4 & 62.5 \\
\bottomrule
\end{tabular}
\caption{Tactile success rates and activated FFN compute relative to the dense baseline. Dashes indicate configurations evaluated only on UniVTAC.}
\label{tab:rebuttal_tactile_controls}
\end{table}

Under matched CALVIN inference settings (batch size one, BF16, A100-80GB), dense $\pi_{0.5}$ and \ourmethod use 3.41 and 4.06 TFLOPs per action chunk, respectively, an increase of about 19\%. Latency is 254 and 267--279 ms per chunk, and peak GPU memory is 7.6 and 11.3 GB, respectively. The copied Routed Experts add 1.81 billion parameters.

\end{document}